\pdfoutput=1
\documentclass[conference]{IEEEtran}
\usepackage{times}

\usepackage[numbers,sort]{natbib}
\usepackage{multicol}
\usepackage[bookmarks=true]{hyperref}
\usepackage{amsmath, amssymb}
\usepackage{bbm}
\usepackage{dsfont} 
\usepackage{tikz}
\usepackage{booktabs}
\usepackage{placeins}
\usetikzlibrary{positioning}
\usetikzlibrary{positioning,arrows.meta,calc}
\usetikzlibrary{positioning,arrows.meta,calc,shapes.misc}
\usepackage{xcolor}
\definecolor{cmdA}{HTML}{E69F00}   
\definecolor{cmdN}{HTML}{0072B2}   
\definecolor{cmdB}{HTML}{CC79A7}   

\begin{document}

\title{Command by Counterfactual: \\Causally Steerable and Explainable Diffusion and Reinforcement Learning Policies}

\author{\authorblockN{Josh Rountree and Julie A. Shah}
\authorblockA{Massachusetts Institute of Technology \\
Department of Aeronautics and Astronautics}}

\maketitle

\begin{abstract}
Imagine a world where we could ask our robots, “what if you had chosen differently?” We offer a way to not only ask this question but also direct a robot to act on it. In doing so, we offer quantifiable trustworthiness of robot explanations and steering outcomes beyond correlational measures. Robot policies can reach a stated goal without depending on the stated explanation making correlational explanations and ignorable steering inputs less trustworthy. We propose Command by Counterfactual (CbC), a training method for reinforcement learning and post-training diffusion policies in which a policy causally achieves outcomes under human-interpretable concepts. CbC rolls out natural and counterfactual trajectories from the policy's own states under shared random numbers, rewarding each for its intended outcome, which also yields direct estimates of each concept's probability of necessity and sufficiency. Preliminary results in four simulated domains, from grid worlds to a Franka Panda arm, show that CbC makes policies' explanations necessary and sufficient for their outcomes, and thus causal handles for commanding the policy mid-task over human-meaningful concepts. Overall, CbC enables us to ask a robot “what if?”, verify its answer causally, and direct it accordingly.

\end{abstract}

\IEEEpeerreviewmaketitle

\section{Introduction}

This work endeavors to make diffusion and reinforcement learning (RL) policies explainable, steerable, and trustworthy in human-oriented ways. Toward explainability, we enable policies to state what they are doing over human-meaningful concepts. Toward steerability, we enable policies that can be tasked and retasked over human-meaningful concepts at any point. Toward trustworthiness, we enable both the policy's explanations and the means by which to steer it to be quantifiably necessary and sufficient for the explanation's or steering command's associated outcome. In particular, we propose CbC: Command by Counterfactual, a training method applicable to both RL policies and post-training of diffusion policies that enables a policy's explanation to be a causal handle by which to steer the policy. CbC's training method makes that explanation-as-a-steering-handle necessary and sufficient for the policy's associated outcome. We view the quantification of necessity and sufficiency to be measures of the policy's explanation and compliance that accuracy- and success-rate-based measures miss. Overall, our method results in quantifiably trustworthy policies whose explanations and steering outcomes are not just probabilistically reliable, but causally so. It serves as a step toward collaborative robotics where robots share their intent and people can redirect them over human-meaningful concepts in a quantifiably trustworthy way. We view the work as a form of value alignment. 

Prior RL work adds steering inputs to policies, such as language goals \citep{jiang2019hal}, subtasks passed from a manager to a worker \citep{arocaouellette2025ha2}, and commands \citep{leenders2026command, roy2022causalselftalk}. Whether the policy's outcomes causally depend on those inputs is rarely measured. Steering a pretrained diffusion policy mid-task can push it out of distribution and cause execution failures \citep{wang2025itps}. Steerability is associated with how much the training data of different tasks overlap, and it improves when training data include instruction changes mid-execution \citep{chen2026resteer}. The policy's training data may not include examples of transitioning to task $B$ when midway through task $A$. For RL, a policy's own experience rarely includes pursuing a command it would not choose from the state it is in. As demonstrations used to train diffusion policies via behavior cloning can be expensive to collect, simply including such transition examples may be infeasible to manually capture. Furthermore, including task transition examples does not ensure the data support transitioning reliably from any task to any other at any point. 

Overall, CbC takes a factorized commander-executor policy with the commander selecting human-interpretable concepts for the executor to pursue. These concepts serve as explanations. From random states visited by the policy, we roll out natural and counterfactual branches in which a concept is imposed or banned and train the policy to achieve the concept's intended outcome on each branch. The outcomes of these branches are used to measure how necessary and sufficient the concept explanations are for policy outcomes. When they are highly so, the explanations become a causal handle to steer the same policy toward human-interpretable outcomes. 

We test the following hypotheses:

\textbf{H1, Trustworthy Explanations:} CbC's training drives the policy's explanations to be necessary and sufficient for the policy's outcomes. Measured by the probabilities of causation \citep{pearl2009causality, tian2000probabilities}. Compared against policies trained without CbC.

\textbf{H2, Commandability:} CbC's training makes these explanations causal handles for commanding the policy to achieve desired outcomes. Measured by imposing and banning explanations mid-task and observing the resulting key events. Compared against policies trained without CbC and other steering methods.

\section{Related Work}

\subsection{Steering Learned Policies}
Diffusion policies make behavior steerable by guiding or conditioning trajectories on rewards, goals, and constraints \citep{janner2022diffuser, ajay2023decisiondiffuser}. DSRL steers frozen diffusion policies by implementing RL over their input noise \citep{wagenmaker2025dsrl}, and ITPS redirects pretrained policies toward a person's inputs at inference time \citep{wang2025itps}. ReSteer trains multitask robot policies to accept redirection \citep{chen2026resteer}, and DeRail fine-tunes policies on successfully steered continuations and evaluates them without steering \citep{hong2026derail}.

\subsection{Semantic Steering Commanders and Executors}
HAL and HA$^2$ train high-level policies to choose language instructions or human-interpretable subtasks for a lower-level executor to carry out \citep{jiang2019hal, arocaouellette2025ha2}. \citet{leenders2026command} train command-conditioned RL policies under success-rate constraints for each command and test the commands by intervention. \citet{roy2022causalselftalk} train agents to report their beliefs to themselves and test whether replacing that report changes their behavior. CbC uses a single concept interface as a causal handle both for the policy's own concept choices and for external commands on the policy's behavior.

\subsection{Training Through Branches and Teachers}
CounterPlay backtracks from failures to earlier states, reattempts them under alternative policy styles, and distills the successful reattempts into the policy \citep{wei2026counterplay}. Branching from policy-visited states with shared random numbers has precedent in TRPO's vine approach \citep{schulman2015trpo}. In Expert Iteration, a network imitates a tree-search teacher, and the improved network then guides the next search \citep{anthony2017exit}. SUDD distills a planner teacher's successful attempts into a diffusion policy \citep{ha2023sudd}. CbC branches trajectories via $\mathrm{do}(c)$ interventions from states the policy visits and rewards branches for achieving $c$'s desired outcome and optionally uses search teachers in training to improve counterfactual branch performance.

\subsection{Counterfactual Evaluation of Commands}
Paired rollouts from matched states have been used to separate task success from instruction following. DTU-Bench restores selected mid-task states and continues each under the original or the updated instruction \citep{jiang2026dtubench}. ManipScope replays identical initial states under instructions for different goals \citep{li2026manipscope}. Probabilities of causation make necessity and sufficiency of causes on effects quantifiable \citep{pearl2009causality}. From observational and interventional frequencies alone, measures of necessity and sufficiency are generally only bounded estimates, and point estimates require further assumptions such as monotonicity \citep{tian2000probabilities}. Shared random numbers let policies be compared on the same simulated trajectories \citep{ng2000pegasus}, and Gumbel-max structural causal models generate counterfactual trajectories from shared noise \citep{oberst2019gumbel}. Under the structural causal model specified by our simulator, policy, and intervention approach with shared random numbers, counterfactual branches give each state's potential outcomes supporting Monte Carlo estimates of necessity and sufficiency of concept effects on outcomes.

\section{Training Method}

Let $\mathcal{C}$ be a set of human-interpretable concepts and $\mathcal{C}(s)\subseteq\mathcal{C}$ the concepts possible from state $s$. Each concept $c$ has an associated key event $e$ that indicates it is fulfilled (e.g. the gripper reaching the red block). We use a subscript for an intervention, so $e_c$ is $e$ under the command $\mathrm{do}(c)$. We note two positivity, or data support, challenges: (1) command positivity, $P(c\mid s)>0$ for every $c\in\mathcal{C}(s)$ where $s$ are possible states in the task, and (2) outcome positivity, $P(e\mid \mathrm{do}(c),s)>0$. Simply exposing a policy to all commands across all states (command positivity) does not ensure that the policy is proficient in fulfilling those commands across all states (outcome positivity). To make both measurable, we factorize a policy as
\begin{equation}
\pi(a,c\mid s)=\pi_\phi(c\mid s)\,\pi_\psi(a\mid s,c)
\label{eq:factorization}
\end{equation}
where the commander $\pi_\phi(c\mid s)$ chooses a concept based on the state and the executor $\pi_\psi(a\mid s,c)$ acts to fulfill it. The policy is thus explainable over $\mathcal{C}$ such that it can communicate the concept $c$ it is pursuing.

A challenge with such hierarchical policies is that $c$'s key event can reliably occur even when the executor ignores $c$ \citep{langosco2022goal, li2026manipscope}. A commander may declare ``red'' and the gripper then reach the red block only because the state was already leading it there, so that commanding ``blue'' in the same state would still reach red. The executor's actions need only be correlated with $c$ rather than caused by it \citep{florensa2017snn}. Since $c\sim\pi_\phi(\cdot\mid s)$ and $a\sim\pi_\psi(\cdot\mid s,c)$, $c$ and $a$ share the common cause $s$ (Fig.~\ref{fig:scm}). An executor that ignores $c$ such that $\pi_\psi(a\mid s,c)=\pi_\psi(a\mid s)$ can thus still produce $P(e\mid c)\approx 1$. In short, proficient policies can ignore their explanations $c$ and still appear to follow them. Detecting this requires intervening on $c$, since natural play rarely shows the executor under concepts the commander did not choose, and that intervention should be representative.

\subsection{Hierarchical Policy as a Structural Causal Model}

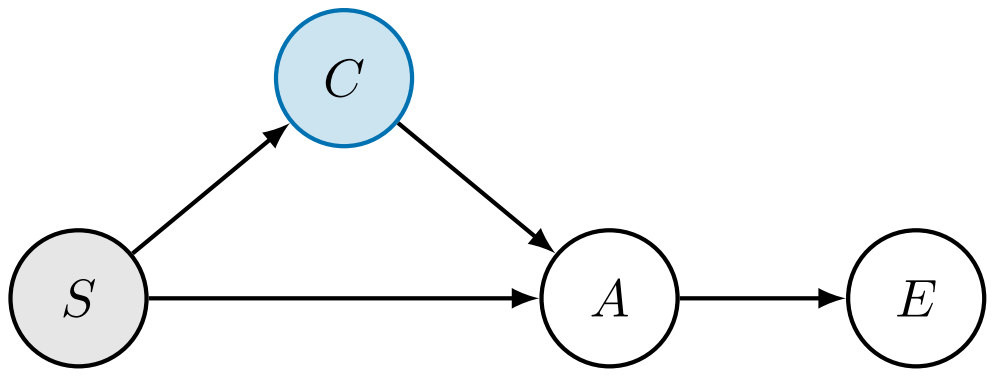
\begin{figure}[t]
\centering
\begin{tikzpicture}[
    node distance=0.8cm and 1.1cm,
    var/.style={circle, draw, minimum size=0.9cm, inner sep=0pt},
    obs/.style={var, draw=cmdN, fill=cmdN!20},
    root/.style={var, fill=black!10},
    >=latex, thick
]
  \node[root] (S) {$S$};
  \node[obs, above right=of S] (C) {$C$};
  \node[var, below right=of C] (A) {$A$};
  \node[var, right=of A] (E) {$E$};

  \draw[->] (S) -- (C);
  \draw[->] (C) -- (A);
  \draw[->] (S) -- (A);
  \draw[->] (A) -- (E);
\end{tikzpicture}
\caption{Structural Causal Model Over State $S$, Concept or Command $C$, Action $A$, and First Key Event $E$.}
\label{fig:scm}
\end{figure}

A first step is to improve the trustworthiness of the policy's explanations. The factorized policy of Eq.~\eqref{eq:factorization} places the concept between state and action, which we represent as a structural causal model (SCM) \citep[Sec.~7.1]{pearl2009causality} over state $S$, concept $C$, action $A$ and first key event $E$ (Fig.~\ref{fig:scm}). We aim for trajectories of $a$ to result in the key event $e$ such that concept $c$ is satisfied (e.g. a policy pursuing concept ``reach the red block'' fulfills that associated key event).

This SCM makes it evident how such a hierarchical policy may ignore its own concepts $c$ by bypassing them through the direct $S \to A$ edge. For explanations to be trustworthy, a change in $c$ to $c'$ must produce an associated change in $a$ or its distribution such that $e'_{c'}$ occurs, where $c'$ is any concept other than $c$ and $e'_{c'}$ means $c$'s key event does not come first under $\mathrm{do}(c')$.
\subsection{Necessity and Sufficiency of Concepts on Outcomes}

To achieve this, we choose to encourage concept $c$ to be necessary and sufficient for the achievement of $e$. We first need means to measure them. Here, necessity is defined as the lack of $c$ implying the lack of $e$ (i.e. $c' \Rightarrow e'$) and sufficiency is defined as the presence of $c$ implying the presence of $e$ (i.e. $c \Rightarrow e$). This is to say that if the policy explains its actions as $c$ and achieves $e$, it would not have achieved $e$ had $c$ been removed (necessity), and if it does not explain its actions as $c$ and does not achieve $e$, it would have achieved $e$ had $c$ been imposed (sufficiency).

To quantify this, we leverage the probabilities of necessity ($\mathrm{PN}$), sufficiency ($\mathrm{PS}$), and necessity and sufficiency ($\mathrm{PNS}$) of \citet[Ch.~9]{pearl2009causality} and \citet{tian2000probabilities} as
\begin{align}
\mathrm{PN}  &= P(e'_{c'} \mid c, e) \label{eq:pn} \\
\mathrm{PS}  &= P(e_c \mid c', e') \label{eq:ps} \\
\mathrm{PNS} &= P(e_c, e'_{c'}) \label{eq:pns}
\end{align}
where $e'$ represents the lack of $e$, and a subscript denotes the outcome under an intervention: $e_c$ under $\mathrm{do}(c)$ and $e'_{c'}$ under $\mathrm{do}(c')$.

This allows us to quantify the necessity, sufficiency, and their joint of any concept explanation $c$ with the policy's outcome $e$. In following sections, we will endeavor to drive the policy's explanations $c$ to be highly necessary and sufficient to its outcomes as a way to improve their trustworthiness.

In this work, we interpret trustworthy explanations as those that score high on PN, PS, and PNS for policies that are sufficiently proficient on the tasks at hand. We do not take concept accuracy alone to imply trustworthiness (e.g. $P(c\mid s,a)$, common in explainability approaches). That explanations are well correlated with their associated actions and/or states does not mean that they are necessary and sufficient for their associated outcomes, since concept representations may be bypassed as in Fig.~\ref{fig:scm}.

\subsection{Computing Counterfactual Values}

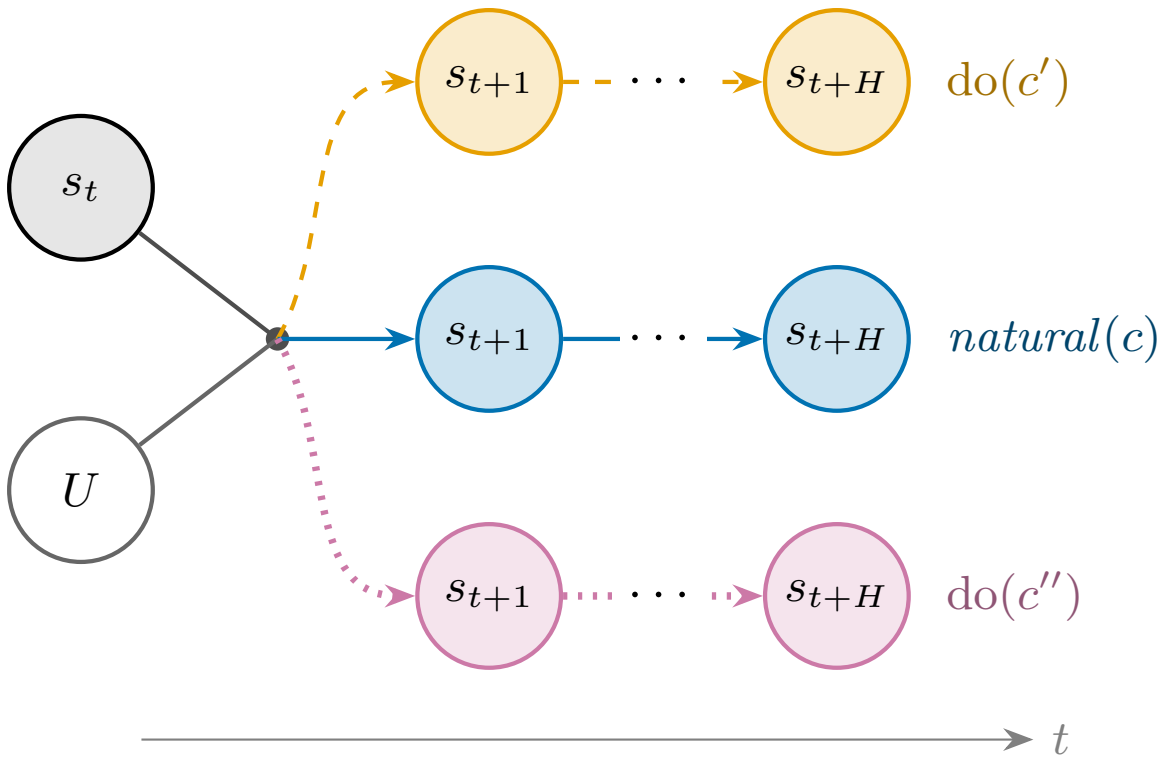
\begin{figure}[t]
\centering
\begin{tikzpicture}[
    >=Stealth, font=\small,
    state/.style={circle, draw=black, fill=white, minimum size=0.95cm, inner sep=0pt, thick},
    root/.style={state, fill=black!10},
    noise/.style={state, draw=black!60},
    edge/.style={-{Stealth[length=2mm]}, thick},
]
  \node[root] (s0) at (-0.4,1.0) {$s_t$};
  \node[noise] (U) at (-0.4,-1.0) {$U$};
  \coordinate (j) at (0.9,0);
  \fill[black!70] (j) circle (2.2pt);
  \draw[thick, black!70] (s0) -- (j);
  \draw[thick, black!60] (U) -- (j);
  \def\xa{2.3} \def\xb{4.6}

  \node[state, draw=cmdA, fill=cmdA!20] (a1) at (\xa, 1.7) {$s_{t+1}$};
  \node[state, draw=cmdA, fill=cmdA!20] (a2) at (\xb, 1.7) {$s_{t+H}$};
  \draw[edge, draw=cmdA, dashed] (j) to[out=60,in=180] (a1);
  \draw[edge, draw=cmdA, dashed] (a1) -- node[midway, fill=white, inner sep=1.5pt, font=\normalsize] {$\cdots$} (a2);
  \node[anchor=west, text=cmdA!70!black] at (5.2,1.7) {$\mathrm{do}(c')$};

  \node[state, draw=cmdN, fill=cmdN!20] (b1) at (\xa, 0) {$s_{t+1}$};
  \node[state, draw=cmdN, fill=cmdN!20] (b2) at (\xb, 0) {$s_{t+H}$};
  \draw[edge, draw=cmdN] (j) -- (b1);
  \draw[edge, draw=cmdN] (b1) -- node[midway, fill=white, inner sep=1.5pt, font=\normalsize] {$\cdots$} (b2);
  \node[anchor=west, text=cmdN!60!black] at (5.2,0) {$\mathit{natural}(c)$};

  \node[state, draw=cmdB, fill=cmdB!20] (c1) at (\xa,-1.7) {$s_{t+1}$};
  \node[state, draw=cmdB, fill=cmdB!20] (c2) at (\xb,-1.7) {$s_{t+H}$};
  \draw[edge, draw=cmdB, dotted, line width=1.4pt] (j) to[out=-60,in=180] (c1);
  \draw[edge, draw=cmdB, dotted, line width=1.4pt] (c1) -- node[midway, fill=white, inner sep=1.5pt, font=\normalsize] {$\cdots$} (c2);
  \node[anchor=west, text=cmdB!70!black] at (5.2,-1.7) {$\mathrm{do}(c'')$};

  \draw[-{Stealth[length=2mm]}, gray] (0,-2.65) -- (5.9,-2.65) node[right, gray] {$t$};
\end{tikzpicture}
\caption{Counterfactual Rollouts From the Same State $s_t$ and Noise $U$. The natural branch holds the commander's choice $c$, and $c'$, $c''$ are other possible concepts.}
\label{fig:rollouts}
\end{figure}

The probabilities of causation of Eqs. \ref{eq:pn}, \ref{eq:ps}, and \ref{eq:pns} are counterfactual values. For example, PN asks: had $c$ been absent, would $e$ have failed to occur, given that $c$ was present and $e$ did occur? Similarly, PS asks: had $c$ been present, would $e$ have occurred, given that $c$ was absent and $e$ did not occur? Normally, such counterfactual values are not computable exactly in the real world on observational data; however, we leverage the same simulation environments used to train RL and post-train diffusion models to roll out both natural and counterfactual trajectories from any given state, thereby giving us values to compute the probabilities of causation (Fig. \ref{fig:rollouts}).

We describe natural and counterfactual rollouts as branching. From a given state, a natural rollout that holds the commander's draw $c \sim \pi_\phi(c\mid s)$ via $\pi_\psi(a\mid s,c)$ and counterfactual rollouts set via $\mathrm{do}(c')$ for each other concept $c'\in\mathcal{C}(s)$ are performed as seen in Fig. \ref{fig:rollouts}. Whether $e$ occurs on each of these branches constitutes the data required to calculate the probabilities of causation in Eqs. \ref{eq:pn}, \ref{eq:ps}, and \ref{eq:pns}.

The formulation of structural causal models includes exogenous noise terms such that each endogenous variable is a function of its parents and its own noise term, which for Fig.~\ref{fig:scm} gives
$$C = f_C(S, U_C), \quad A = f_A(S, C, U_A), \quad E = f_E(A, U_E).$$
For the branches of Fig. \ref{fig:rollouts}, each must share common noise terms $U=(U_C, U_A, U_E)$ to be rigorous counterfactuals. As such, we reuse the same random seeds for the commander, the executor, and the environment such that $U$ is held fixed and only the intervened $c$ changes, with the commander's categorical choice coupled across branches by the Gumbel-max structural causal model \citep{oberst2019gumbel}. This ensures each branch is a rigorous counterfactual from the same state. This allows us to compute PNS exactly per state instead of bounding per \citet{tian2000probabilities}.

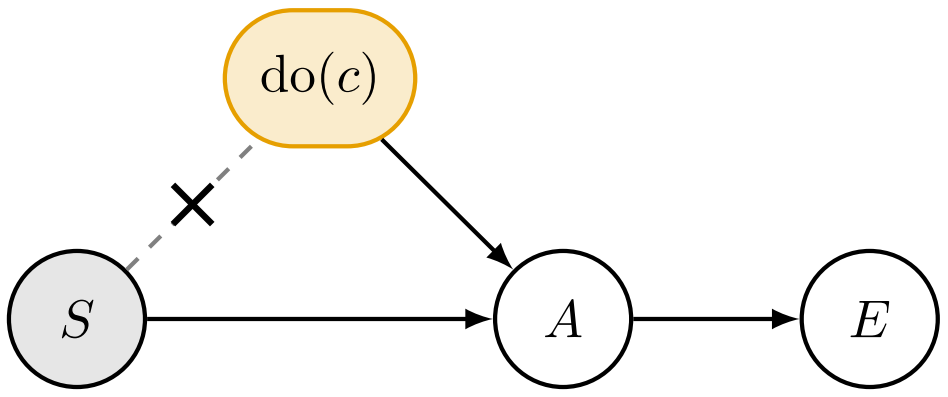
\begin{figure}[t]
\centering
\begin{tikzpicture}[
    node distance=0.8cm and 1.1cm,
    var/.style={circle, draw, minimum size=0.9cm, inner sep=0pt},
    root/.style={var, fill=black!10},
    intv/.style={rounded rectangle, draw=cmdA, fill=cmdA!20, minimum height=0.9cm, minimum width=1.4cm, inner sep=2pt},
    >=latex, thick
]
  \node[root] (S) {$S$};
  \node[intv, above right=of S] (C) {$\mathrm{do}(c)$};
  \node[var, below right=of C] (A) {$A$};
  \node[var, right=of A] (E) {$E$};

  \draw[gray, dashed] (S) -- (C) coordinate[midway] (m);
  \draw[line width=1.2pt] ($(m)+(-0.13,-0.13)$) -- ($(m)+(0.13,0.13)$);
  \draw[line width=1.2pt] ($(m)+(-0.13,0.13)$) -- ($(m)+(0.13,-0.13)$);

  \draw[->] (C) -- (A);
  \draw[->] (S) -- (A);
  \draw[->] (A) -- (E);
\end{tikzpicture}
\caption{Intervened SCM. Setting the Command With $\mathrm{do}(c)$ Severs the Edge From State $S$ to Command $C$.}
\label{fig:scm_do}
\end{figure}

Overall, to train trustworthy policies that score high on PN, PS, PNS, we take an interventional approach. In the counterfactual branching of Fig. \ref{fig:rollouts}, we intervene on the factorized policy of Eq. \ref{eq:factorization} by setting $c$ drawn from $\pi_\phi(c\mid s)$ to a counterfactual value via $\mathrm{do}(c)$ for every $c \in \mathcal{C}(s)$. This amounts to the SCM of Fig. \ref{fig:scm_do}.

\subsection{Counterfactual Concept Proficiency}

This counterfactual branching addresses the command positivity concern of $P(c\mid s)>0$; however, it does not address the outcome positivity issue of $P(e\mid\mathrm{do}(c),s)>0$. Specifically, we desire that $\pi(a,c\mid s)$ is proficient for any given $c$ at any task-relevant state $s$. In fact, the counterfactual $\mathrm{do}(c')$ branches are out of the policy's distribution. To address this, we incentivize all branches to achieve their associated key events via a reward mechanism.

Let the outcome value of a concept be $Y=\gamma^T \mathds{1}[e]$ with discount $\gamma$, time to complete $c$ as $T$, and $e$ the event that $c$'s key event is the first key event achieved. This has non-zero positive value if $c$'s key event is the first key event, discounted by the time $T$ taken to achieve it, and no value for achieving incorrect key events.

Natural and counterfactual branches are rewarded for achieving their associated key events. For natural branches, the expected outcome $V^{\mathrm{nat}}$ is an outcome expectation over all possible commands $c \in \mathcal{C}(s)$ and all $s$ from the distribution $d^{\pi}$ of states visited by the policy $\pi(a,c\mid s)$ (Eq. \ref{eq:factorization}) weighted by the probability that the commander $\pi_\phi(c\mid s)$ would draw $c$.

\begin{equation}
    V^{\mathrm{nat}} = \mathbb{E}_{s\sim d^{\pi}}\Big[\sum_{c\in\mathcal{C}(s)}
  \pi_\phi(c\mid s)\,\mathbb{E}\big[Y\mid s, c\big]\Big]
\label{eq:s_nat}
\end{equation}

Counterfactual branches are similarly rewarded to achieve their associated key events, $\mathbb{E}[Y\mid s,\mathrm{do}(c)]$, for every $c\in\mathcal{C}(s)$ at states $s\sim d^{\pi}$.

\subsection{Counterfactuals as Steerable Commands}

Taken a step further, rewarding counterfactual branches expands outcome positivity, $P(e\mid\mathrm{do}(c),s)>0$, so that $\mathrm{do}(c)$ commands achieve their key events across a broad range of task-relevant states. We later show this enables steering RL and diffusion policies mid-trajectory.

A limitation of drawing branch states only from $d^{\pi}$ is that it underweights the states where the commander would not choose $c$, which are the states a command must redirect the policy from. Let $q_c(s)$ be the distribution of states where the commander $\pi_\phi(c\mid s)$ is less likely to draw command $c$,
\begin{equation}
q_c(s)\propto d^{\pi}(s)\,\big(1-\pi_\phi(c\mid s)\big),\qquad s\in\{s : c\in\mathcal{C}(s)\}.
\label{eq:q_c}
\end{equation}
We then draw a fraction $\eta$ of the branch states for each $c$ from $q_c$, which expands the states from which the executor achieves $e$ under $\mathrm{do}(c)$ and gives the counterfactual objective
\begin{equation}
\begin{split}
  V^{\mathrm{do}} ={}& (1-\eta)\,\mathbb{E}_{s\sim d^{\pi}}
    \sum_{c\in\mathcal{C}(s)}\mathbb{E}\big[Y\mid s,\mathrm{do}(c)\big]\\
  &+\eta\sum_{c\in\mathcal{C}}\mathbb{E}_{s\sim q_c}\,\mathbb{E}\big[Y\mid s,\mathrm{do}(c)\big].
\end{split}
\label{eq:s_cf_ps}
\end{equation}

Objectives for the commander, $\pi_\phi(c\mid s)$, and executor, $\pi_\psi(a\mid s,c)$, are then constructed as
\begin{align}
J_\phi &= \mathbb{E}_{\tau\sim\pi}\big[G(\tau)\big] + \beta_\phi\,V^{\mathrm{nat}}
\label{eq:j_phi}\\
J_\psi &= V^{\mathrm{do}} + \beta_\psi\,V^{\mathrm{nat}},
\label{eq:j_psi}
\end{align}
where $G(\tau)$ is the task return and $\beta_\phi, \beta_\psi$ are hyperparameters (standard entropy bonuses omitted). $J_\phi$ trains the commander $\pi_\phi(c\mid s)$ to accomplish the overall task and remain coherent with the executor $\pi_\psi(a\mid s,c)$ (i.e. the key event that follows matches the declared $c$). $J_\psi$ trains the executor to fulfill every command $c$ from a wide range of states, not only the commander's own choices. $V^{\mathrm{nat}}$ alone would reward an executor that ignores $c$, and $V^{\mathrm{do}}$ is what makes the executor depend on $c$.

A critic is trained to predict task value, first key event, and commanded outcome via $\mathcal{L}_\theta$, which also provides the baselines for both objectives. Overall, the policy is trained jointly via
\begin{equation}
    \mathcal{L}=-J_\phi-J_\psi+\mathcal{L}_\theta
\end{equation}

\section{Evaluation Method}

We now turn our attention to whether commands, from the commander policy or imposed via $\mathrm{do}(c)$, are necessary and/or sufficient for their desired key events. The policy is evaluated on states from its own play. At random intervals we capture the state $s_i$ and random number stream $U_i$. We then replay, up to horizon $H$ reusing $U_i$, a natural branch that holds the commander's draw $C_i\sim\pi_\phi(\cdot\mid s_i)$, and for every $c\in\mathcal{C}(s_i)$ a $\mathrm{do}(c)$ branch and a $\mathrm{do}(c')$ branch that bans $c$, in which the commander draws from $\mathcal{C}(s_i)\setminus\{c\}$. The evaluation is primarily based on whether $c$'s key event is the first to be achieved within $H$ on the natural, $\mathrm{do}(c)$ and $\mathrm{do}(c')$ branches.

Using the same saved random noise $U_i$ across all branches ensures (1) the natural branch is reproduced exactly and (2) the counterfactual branches give the potential outcomes under $\mathrm{do}(c)$ and $\mathrm{do}(c')$ \citep{pearl2010consistency}. This enables us to calculate the probabilities of causation from Eqs. \ref{eq:pn}, \ref{eq:ps}, and \ref{eq:pns} directly as Eqs. \ref{eq:pn_computed}, \ref{eq:ps_computed}, and \ref{eq:pns_computed} instead of bounding them via Tian-Pearl \citep{tian2000probabilities}.

For each concept $c$, the sums below run over the $n_c$ saved states in which
$c$ is possible. On saved state $i$, let $c(i)=1$ if the commander chose $c$ ($C_i=c$, the treatment), and let
$e(i)$, $e_c(i)$ and $e_{c'}(i)$ be $1$ if $c$'s key event came first on the natural,
$\mathrm{do}(c)$ and $\mathrm{do}(c')$ branches. Then
\begin{align}
p_{\mathrm{do}} &= \tfrac{1}{n_c}\textstyle\sum_{i} e_c(i),
\qquad
p_{\mathrm{ban}} = \tfrac{1}{n_c}\textstyle\sum_{i} e_{c'}(i),
\label{eq:pdo_pban}\\
\mathrm{PNS} &= \tfrac{1}{n_c}\textstyle\sum_{i} e_c(i)\big(1-e_{c'}(i)\big),
\label{eq:pns_computed}\\
\mathrm{PN} &= \frac{\sum_i c(i)\,e(i)\big(1-e_{c'}(i)\big)}{\sum_i c(i)\,e(i)},
\label{eq:pn_computed}\\
\mathrm{PS} &= \frac{\sum_i \big(1-c(i)\big)\big(1-e(i)\big)\,e_c(i)}{\sum_i \big(1-c(i)\big)\big(1-e(i)\big)}
\label{eq:ps_computed}
\end{align}
the sample frequencies of Eqs.~\eqref{eq:pn}--\eqref{eq:pns} \citep{tian2000probabilities}, with each counterfactual from its branch.

\begin{table}[!t]
\centering
\footnotesize
\setlength{\tabcolsep}{1.5pt}
\caption{Summary over concepts. Means over 3--5 seeds with 90\% intervals. Overcooked shows the range over its five maps.}
\label{tab:summary}
\resizebox{\columnwidth}{!}{%
\begin{tabular}{lccccc}
\toprule
Domain & PN$\uparrow$ & PS$\uparrow$ & PNS$\uparrow$ & $p_{\mathrm{do}}\uparrow$ & $p_{\mathrm{ban}}\downarrow$ \\
\midrule
Robot Warehouse & 1.000{\scriptsize$\pm$0.000} & 0.994{\scriptsize$\pm$0.002} & 0.983{\scriptsize$\pm$0.028} & 0.990{\scriptsize$\pm$0.014} & 0.007{\scriptsize$\pm$0.014} \\
Overcooked & 1.000 & 0.987--1.000 & 0.990--1.000 & 0.991--1.000 & 0.000--0.001 \\
Pac-Man, CbC & 0.954{\scriptsize$\pm$0.027} & 0.942{\scriptsize$\pm$0.038} & 0.934{\scriptsize$\pm$0.035} & 0.954{\scriptsize$\pm$0.028} & 0.023{\scriptsize$\pm$0.009} \\
Pac-Man, no CbC & 0.112{\scriptsize$\pm$0.099} & 0.058{\scriptsize$\pm$0.066} & 0.033{\scriptsize$\pm$0.030} & 0.178{\scriptsize$\pm$0.050} & 0.601{\scriptsize$\pm$0.028} \\
Block reach, CbC & 0.976{\scriptsize$\pm$0.005} & 0.953{\scriptsize$\pm$0.009} & 0.952{\scriptsize$\pm$0.011} & 0.963{\scriptsize$\pm$0.009} & 0.011{\scriptsize$\pm$0.003} \\
Block reach, ITPS & 0.690{\scriptsize$\pm$0.010} & 0.579{\scriptsize$\pm$0.009} & 0.580{\scriptsize$\pm$0.009} & 0.709{\scriptsize$\pm$0.005} & 0.137{\scriptsize$\pm$0.004} \\
Block reach, imitation & 0.807{\scriptsize$\pm$0.053} & 0.719{\scriptsize$\pm$0.056} & 0.724{\scriptsize$\pm$0.053} & 0.806{\scriptsize$\pm$0.034} & 0.083{\scriptsize$\pm$0.018} \\
\bottomrule
\end{tabular}}
\end{table}

\begin{table}[!t]
\centering
\footnotesize
\setlength{\tabcolsep}{3pt}
\caption{Pathway decomposition: the proportion of outcome effect through $c$ versus leaking around $c$. Means over 3 seeds with 90\% intervals.}
\label{tab:decomp}
\begin{tabular}{llcc}
\toprule
Domain & Agent & Share through $c\uparrow$ & Leak$\downarrow$ \\
\midrule
Block reach & CbC & 0.984\,{\scriptsize$\pm$0.004} & 0.023\,{\scriptsize$\pm$0.007} \\
 & ITPS executor & 0.634\,{\scriptsize$\pm$0.030} & 0.273\,{\scriptsize$\pm$0.022} \\
Pac-Man & CbC & 0.978\,{\scriptsize$\pm$0.020} & 0.086\,{\scriptsize$\pm$0.024} \\
 & Without CbC & 0.646\,{\scriptsize$\pm$0.407} & 0.457\,{\scriptsize$\pm$0.137} \\
\bottomrule
\end{tabular}
\end{table}

\section{Policy Architecture}

We aim for architectures to support general claims about explainability and commandability across RL and diffusion policies, following the commander--executor factorization of Eq.~\ref{eq:factorization}.

For all domains, the executor is the domain's ordinary action network, with commands entering through FiLM layers \citep{perez2018film} initialized at zero, so training begins from the unconditioned policy.

When training from scratch (RWARE, Overcooked, Pac-Man), the executor is a standard convolutional network with outputs over actions. The commander is a small multi-layer perceptron (MLP) over the same convolutional features. Both are trained from scratch with proximal policy optimization (PPO) \citep{schulman2017ppo}, jointly with CbC. In the multi-agent domains (RWARE, Overcooked), each agent runs PPO independently \citep{dewitt2020ippo}.

When post-training a pretrained diffusion policy (our custom Franka block-reach task), the executor is that policy \citep{chi2023diffusion}, which outputs short trajectories. It is then post-trained with DPPO \citep{ren2024dppo} using CbC. The commander is a small MLP over robot and block state trained via PPO.

Pac-Man and block-reach tasks leverage a search teacher to provide training targets on counterfactual branches. The policy acts alone with no search.

\section{Preliminary Results}

We include preliminary results on a number of domains in increasing complexity from grid worlds to tasks with a Franka Emika Panda arm in simulation. We present summary results for all domains.

Domains evaluated thus far include Robot Warehouse \citep{bonnet2024jumanji}, Overcooked \citep{gessler2025overcookedv2}, Pac-Man \citep{bonnet2024jumanji}, and a custom task using a Franka Emika Panda arm in simulation \citep{zhu2020robosuite}. In each we define a set of human-meaningful concepts (e.g. Fetch Plate in Overcooked, Eat Lower Right Power Pellet in Pac-Man, reach the blue block with Franka). As a baseline on Pac-Man, we train the same factorized policy without CbC, with the same networks, seeds, and number of training updates but no counterfactual branches.

\textbf{H1: Trustworthy Explanations.} With CbC, the policy's own explanations are highly necessary and sufficient for their key events across domains (Table~\ref{tab:summary}). PNS is at least 0.98 on Robot Warehouse and every Overcooked map, 0.93 on Pac-Man, and 0.95 on block reach. Without CbC, the same Pac-Man policy's PNS is 0.03, and goal-conditioned imitation on block reach reaches 0.72. To test whether behavior actually runs through the explanation, we adapt CCW-Net's interventional evaluation~\cite{rountree2026ccw} to split the outcome differences between matched states into the part that runs through the declared concept and the part that bypasses it. About 98\% runs through $c$ on block reach and Pac-Man, against 63\% for ITPS's executor given the same commands and 65\% for Pac-Man without CbC (Table~\ref{tab:decomp}).

\begin{figure}[t]
\centering
\includegraphics[width=\columnwidth]{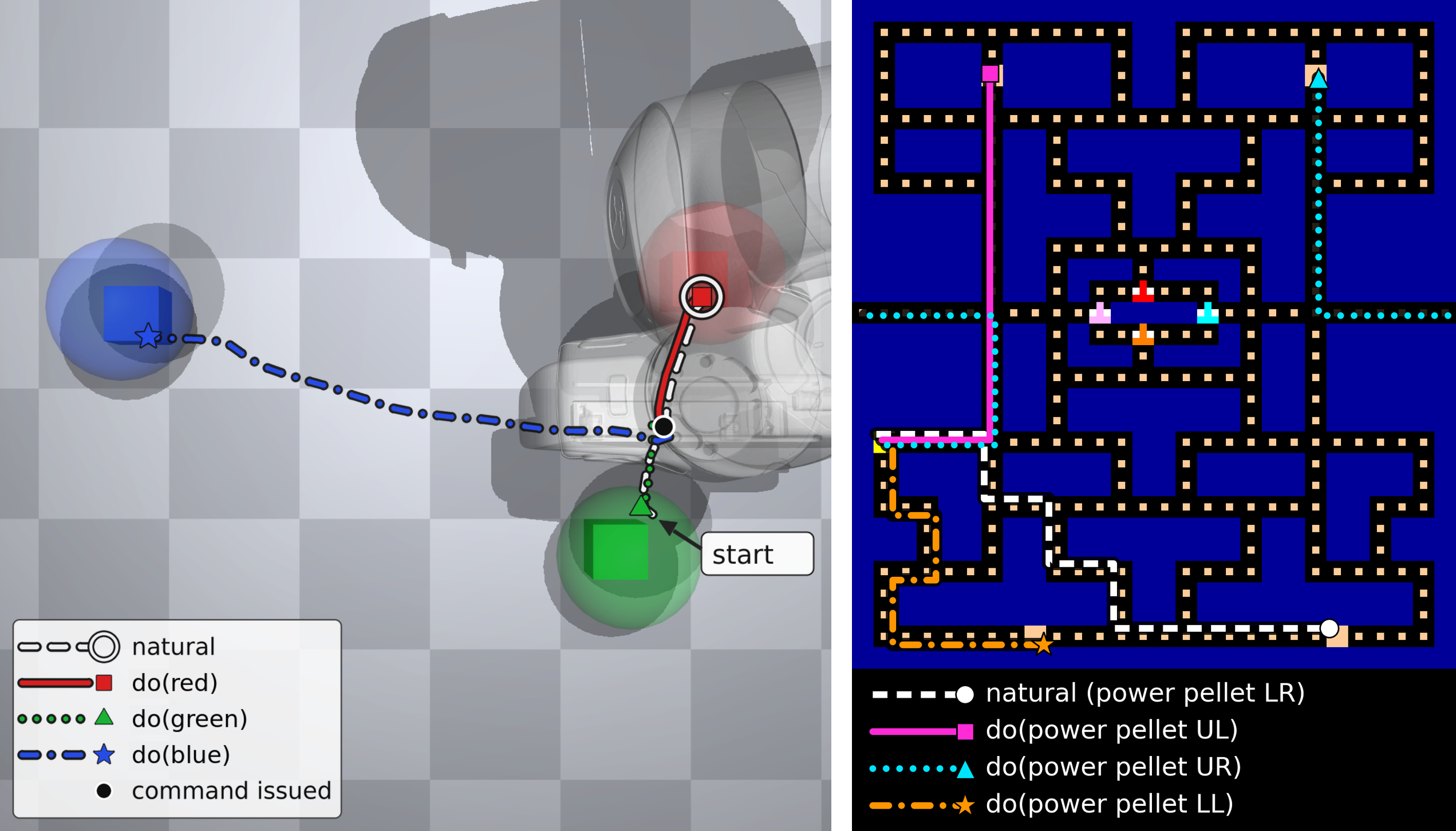}
\caption{Same saved state under natural play and each command, each path ending at its first key event. Left: block reach, where do(red) coincides with natural play (black dot: command issued). Right: Pac-Man, where natural play takes the lower-right power pellet.}
\label{fig:traces}
\end{figure}

\textbf{H2: Commandability.} Imposing a concept produces its key event and banning it prevents it: $p_{\mathrm{do}}$ is at least 0.95 and $p_{\mathrm{ban}}$ at most 0.023 in every domain with CbC (Table~\ref{tab:summary}). Without CbC, imposing a concept in Pac-Man produces its key event only 18\% of the time, and the event still occurs 60\% of the time when the concept is banned. On block reach, CbC and ITPS steer the same behavior-cloned diffusion policy from the same saved states, and CbC's PNS is 0.95 against 0.58 for ITPS. CbC's PN and PS are 0.98 and 0.95 against 0.69 and 0.58 for ITPS, measured for ITPS relative to where its unsteered policy was heading. Fig.~\ref{fig:traces} shows the same saved state under different commands.

\begin{figure}[t]
\centering
\includegraphics[width=\columnwidth]{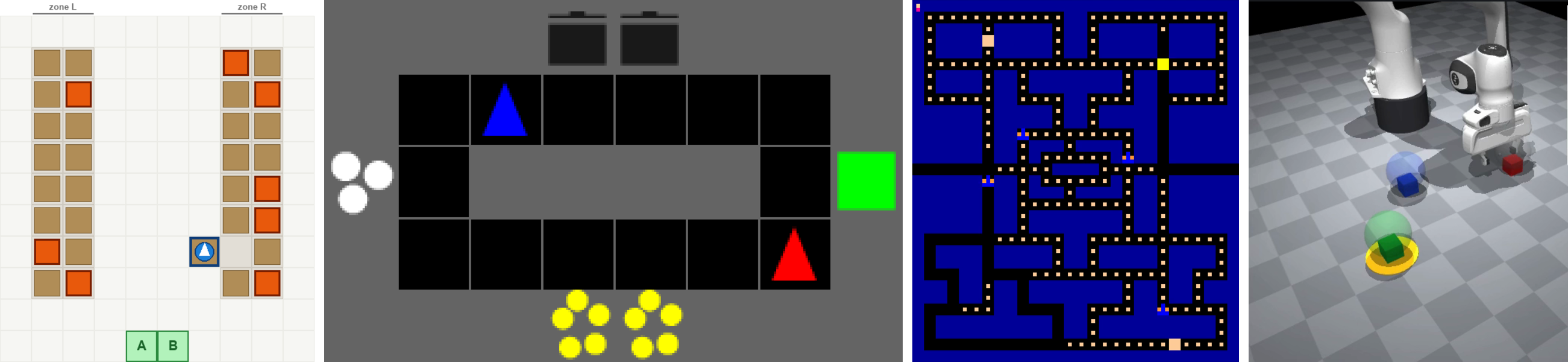}
\caption{Tasks, left to right: Robot Warehouse, Overcooked (Counter Circuit), Pac-Man, and block reach (Franka Panda).}
\label{fig:tasks}
\end{figure}

\section{Conclusion} 
\label{sec:conclusion}

We presented CbC, a training method that makes a policy's human-interpretable concept explanations necessary and sufficient for their outcomes and usable as causal handles to command the policy over those concepts. Preliminary results in four simulated domains support both hypotheses: the probability of a concept being necessary and sufficient for its named outcome is at least 0.93 in every domain, about 98\% of the outcome effect runs through the concept on block reach and Pac-Man, and imposing or banning a concept mid-task produces or prevents its key event. In continued work, additional tasks and comparisons will be explored.

\bibliographystyle{plainnat}
\bibliography{references}

@article{pearl2010consistency,
  author  = {Judea Pearl},
  title   = {\href{https://doi.org/10.1097/EDE.0b013e3181f5d3fd}{On the Consistency Rule in Causal Inference: Axiom, Definition, Assumption, or Theorem?}},
  journal = {Epidemiology}, volume = {21}, number = {6}, pages = {872--875}, year = {2010}
}

@inproceedings{oberst2019gumbel,
  author    = {Michael Oberst and David Sontag},
  title     = {\href{https://proceedings.mlr.press/v97/oberst19a.html}{Counterfactual Off-Policy Evaluation with {G}umbel-Max Structural Causal Models}},
  booktitle = {ICML}, year = {2019}
}

@inproceedings{bonnet2024jumanji,
  author    = {Cl{\'e}ment Bonnet and others},
  title     = {\href{https://proceedings.iclr.cc/paper_files/paper/2024/hash/d6c38e81801a8d10afeabdb0a32fca8a-Abstract-Conference.html}{Jumanji: A Diverse Suite of Scalable Reinforcement Learning Environments in {JAX}}},
  booktitle = {ICLR}, year = {2024}
}

@inproceedings{gessler2025overcookedv2,
  author    = {Tobias Gessler and others},
  title     = {\href{https://proceedings.iclr.cc/paper_files/paper/2025/hash/9d521f48cd3a9b218290a274af16905a-Abstract-Conference.html}{{OvercookedV2}: Rethinking {Overcooked} for Zero-Shot Coordination}},
  booktitle = {ICLR}, year = {2025}
}

@inproceedings{rountree2026ccw,
  author    = {Josh Rountree and Pulkit Verma and Oswin So and Chuchu Fan and Julie A. Shah},
  title     = {\href{https://arxiv.org/abs/2611.14407}{Causal Concept Explanations for Deep Neural Models}},
  booktitle = {NeurIPS}, year = {2026}
}

@misc{zhu2020robosuite,
  author       = {Yuke Zhu and others},
  title        = {\href{https://arxiv.org/abs/2009.12293}{robosuite: A Modular Simulation Framework and Benchmark for Robot Learning}},
  howpublished = {arXiv:2009.12293}, year = {2020}
}

@article{tian2000probabilities,
  author  = {Jin Tian and Judea Pearl},
  title   = {\href{https://doi.org/10.1023/A:1018912507879}{Probabilities of Causation: Bounds and Identification}},
  journal = {Annals of Mathematics and Artificial Intelligence}, volume = {28}, number = {1--4}, pages = {287--313}, year = {2000}
}

@misc{dewitt2020ippo,
  author       = {Christian {Schroeder de Witt} and others},
  title        = {\href{https://arxiv.org/abs/2011.09533}{Is Independent Learning All You Need in the {StarCraft} Multi-Agent Challenge?}},
  howpublished = {arXiv:2011.09533}, year = {2020}
}

@inproceedings{chi2023diffusion,
  author    = {Cheng Chi and others},
  title     = {\href{https://doi.org/10.15607/RSS.2023.XIX.026}{Diffusion Policy: Visuomotor Policy Learning via Action Diffusion}},
  booktitle = {RSS}, year = {2023}
}

@inproceedings{ren2024dppo,
  author    = {Allen Z. Ren and others},
  title     = {\href{https://proceedings.iclr.cc/paper_files/paper/2025/hash/c0749c39aaff9e9e4c91f7118bf21b1e-Abstract-Conference.html}{Diffusion Policy Policy Optimization}},
  booktitle = {ICLR}, year = {2025}
}

@inproceedings{wang2025itps,
  author    = {Yanwei Wang and others},
  title     = {\href{https://doi.org/10.1109/ICRA55743.2025.11127931}{Inference-Time Policy Steering Through Human Interactions}},
  booktitle = {ICRA}, year = {2025}
}

@inproceedings{janner2022diffuser,
  author    = {Michael Janner and Yilun Du and Joshua Tenenbaum and Sergey Levine},
  title     = {\href{https://proceedings.mlr.press/v162/janner22a.html}{Planning with Diffusion for Flexible Behavior Synthesis}},
  booktitle = {ICML}, year = {2022}
}

@inproceedings{ajay2023decisiondiffuser,
  author    = {Anurag Ajay and others},
  title     = {\href{https://openreview.net/forum?id=sP1fo2K9DFG}{Is Conditional Generative Modeling All You Need for Decision-Making?}},
  booktitle = {ICLR}, year = {2023}
}

@inproceedings{wagenmaker2025dsrl,
  author    = {Andrew Wagenmaker and others},
  title     = {\href{https://proceedings.mlr.press/v305/wagenmaker25a.html}{Steering Your Diffusion Policy with Latent Space Reinforcement Learning}},
  booktitle = {CoRL}, year = {2025}
}

@inproceedings{chen2026resteer,
  author    = {Zhenyang Chen and others},
  title     = {\href{https://doi.org/10.15607/RSS.2026.XXII.143}{{ReSteer}: Quantifying and Refining the Steerability of Multitask Robot Policies}},
  booktitle = {RSS}, year = {2026}
}

@misc{hong2026derail,
  author       = {Yitong Hong and others},
  title        = {\href{https://arxiv.org/abs/2611.28803}{{DeRail}: Escaping Trajectory Priors via Counterfactual Action Steering for Mid-Execution Instruction Switching}},
  howpublished = {arXiv:2611.28803}, year = {2026}
}

@inproceedings{jiang2019hal,
  author    = {YiDing Jiang and Shixiang Shane Gu and Kevin P. Murphy and Chelsea Finn},
  title     = {\href{https://proceedings.neurips.cc/paper_files/paper/2019/hash/0af787945872196b42c9f73ead2565c8-Abstract.html}{Language as an Abstraction for Hierarchical Deep Reinforcement Learning}},
  booktitle = {NeurIPS}, year = {2019}
}

@inproceedings{arocaouellette2025ha2,
  author    = {St{\'e}phane Aroca-Ouellette and Miguel Aroca-Ouellette and Katharina von der Wense and Alessandro Roncone},
  title     = {\href{https://doi.org/10.24963/ijcai.2025/457}{Implicitly Aligning Humans and Autonomous Agents through Shared Task Abstractions}},
  booktitle = {IJCAI}, year = {2025}
}

@misc{leenders2026command,
  author       = {Nick Leenders and Roy Lindelauf and Joost van Oijen and Boris {\v{C}}ule},
  title        = {\href{https://arxiv.org/abs/2610.11663}{Constrained Command-Conditioned Reinforcement Learning with Bandit Strategy Selection in Real-Time Strategy Games}},
  howpublished = {arXiv:2610.11663}, year = {2026}
}

@inproceedings{roy2022causalselftalk,
  author    = {Nicholas A. Roy and Junkyung Kim and Neil Rabinowitz},
  title     = {\href{https://proceedings.neurips.cc/paper_files/paper/2022/hash/324bb74b6d557428e21528379eeb7a0c-Abstract-Conference.html}{Explainability via Causal Self-Talk}},
  booktitle = {NeurIPS}, year = {2022}
}

@misc{wei2026counterplay,
  author       = {Jiarong Wei and Yin Wu and Runkai He and Abhinav Valada},
  title        = {\href{https://arxiv.org/abs/2609.21617}{{CounterPlay}: Counterfactual Post-Training for Self-Play Driving Policies}},
  howpublished = {arXiv:2609.21617}, year = {2026}
}

@inproceedings{schulman2015trpo,
  author    = {John Schulman and Sergey Levine and Philipp Moritz and Michael Jordan and Pieter Abbeel},
  title     = {\href{https://proceedings.mlr.press/v37/schulman15.html}{Trust Region Policy Optimization}},
  booktitle = {ICML}, year = {2015}
}

@inproceedings{anthony2017exit,
  author    = {Thomas Anthony and Zheng Tian and David Barber},
  title     = {\href{https://proceedings.neurips.cc/paper_files/paper/2017/hash/d8e1344e27a5b08cdfd5d027d9b8d6de-Abstract.html}{Thinking Fast and Slow with Deep Learning and Tree Search}},
  booktitle = {NIPS}, year = {2017}
}

@inproceedings{ha2023sudd,
  author    = {Huy Ha and Pete Florence and Shuran Song},
  title     = {\href{https://proceedings.mlr.press/v229/ha23a.html}{Scaling Up and Distilling Down: Language-Guided Robot Skill Acquisition}},
  booktitle = {CoRL}, year = {2023}
}

@misc{jiang2026dtubench,
  author       = {Yanran Jiang and C{\'e}cile Paris and Dana Kuli{\'c} and Leimin Tian},
  title        = {\href{https://arxiv.org/abs/2611.34538}{Dynamic Task Update Benchmark ({DTU-Bench}): Evaluating Runtime Task Adaptation in Robotic Manipulation}},
  howpublished = {arXiv:2611.34538}, year = {2026}
}

@misc{li2026manipscope,
  author       = {Jiacheng Li and others},
  title        = {\href{https://arxiv.org/abs/2611.27305}{{ManipScope}: A Diagnostic Benchmark for Instruction Following and Generalization in Robotic Manipulation}},
  howpublished = {arXiv:2611.27305}, year = {2026}
}

@book{pearl2009causality,
  author    = {Judea Pearl},
  title     = {\href{https://doi.org/10.1017/CBO9780511803161}{Causality: Models, Reasoning, and Inference}},
  edition   = {2nd}, publisher = {Cambridge University Press}, year = {2009}
}

@inproceedings{ng2000pegasus,
  author    = {Andrew Y. Ng and Michael I. Jordan},
  title     = {\href{https://arxiv.org/abs/1301.3878}{{PEGASUS}: A Policy Search Method for Large {MDPs} and {POMDPs}}},
  booktitle = {UAI}, year = {2000}
}

@inproceedings{langosco2022goal,
  author    = {Lauro Langosco di Langosco and Jack Koch and Lee D. Sharkey and Jacob Pfau and David Krueger},
  title     = {\href{https://proceedings.mlr.press/v162/langosco22a.html}{Goal Misgeneralization in Deep Reinforcement Learning}},
  booktitle = {ICML}, year = {2022}
}

@inproceedings{perez2018film,
  author    = {Ethan Perez and Florian Strub and Harm de Vries and Vincent Dumoulin and Aaron Courville},
  title     = {\href{https://doi.org/10.1609/aaai.v32i1.11671}{{FiLM}: Visual Reasoning with a General Conditioning Layer}},
  booktitle = {AAAI}, year = {2018}
}

@misc{schulman2017ppo,
  author       = {John Schulman and Filip Wolski and Prafulla Dhariwal and Alec Radford and Oleg Klimov},
  title        = {\href{https://arxiv.org/abs/1707.06347}{Proximal Policy Optimization Algorithms}},
  howpublished = {arXiv:1707.06347}, year = {2017}
}

@inproceedings{florensa2017snn,
  author    = {Carlos Florensa and Yan Duan and Pieter Abbeel},
  title     = {\href{https://openreview.net/forum?id=B1oK8aoxe}{Stochastic Neural Networks for Hierarchical Reinforcement Learning}},
  booktitle = {ICLR}, year = {2017}
}

\end{document}